\pdfoutput=1

\documentclass[10pt,twocolumn,letterpaper]{article}
\usepackage[pagenumbers]{paperstyle}

\usepackage{cuted} %

\usepackage{currfile} %

\usepackage{caption} %

\usepackage{algorithm}
\usepackage{algpseudocode}
\usepackage{multirow}
\usepackage{colortbl}
\definecolor{tabfirst}{HTML}{CFE8CF}
\definecolor{tabsecond}{HTML}{FCF0C8}
\definecolor{oursrow}{HTML}{E6EEF8}
\newcommand{\fst}[1]{\cellcolor{tabfirst}\textbf{#1}}
\newcommand{\snd}[1]{\cellcolor{tabsecond}#1}
\newcommand{\oursrow}{\rowcolor{oursrow}}
\newcommand{\benchname}{NodeGround\xspace}
\usepackage{tikz}
\usetikzlibrary{positioning,arrows.meta,calc}
\usepackage{pifont}
\newcommand{\cmark}{\ding{51}}
\newcommand{\xmark}{\ding{55}}

\usepackage{graphicx}
\usepackage{xspace}
\newcommand{\methodname}{FociAgent\xspace}

\definecolor{linkblue}{rgb}{0.21,0.49,0.74}
\usepackage[pagebackref,breaklinks,colorlinks,allcolors=linkblue]{hyperref}
\hypersetup{pdftitle={FociAgent: A Vision-Language Agent that Answers Whole-Slide Requests with Pixel-Grounded Programs},
  pdfauthor={Runxuan Tang, Ruiyang Yan, Zeyu Liu, Tianyi Zhang, Xiangyu Zhao}, pdfsubject={}, pdfkeywords={}, pdfcreator={}, pdfproducer={}}

\title{\methodname: A Vision-Language Agent that Answers Whole-Slide Requests\\with Pixel-Grounded Programs}

\author{
Runxuan Tang$^{1}$ \quad Ruiyang Yan$^{2}$ \quad Zeyu Liu$^{3,4}$ \quad Tianyi Zhang$^{1}$ \quad Xiangyu Zhao$^{5}$\\[0.5em]
{\normalsize $^{1}$National University of Singapore \quad $^{2}$Sun Yat-sen University \quad $^{3}$National University of Singapore}\\
{\normalsize $^{4}$PuzzleLogic \quad $^{5}$Monash University}
}

\begin{document}
\maketitle
\begin{abstract}
In whole-slide image analysis, users often need to locate, measure and analyse target regions according to a natural-language request, and to obtain the pixel-level evidence behind each answer.
In an image of billions of pixels, however, a target region can be only a few hundred micrometres across: vision-language models struggle to localise and measure such regions, while segmentation models cannot respond flexibly to a request.
We therefore propose a paradigm for whole-slide visual reasoning that turns a natural-language request into an executable program and runs it on verified pixel-level evidence.
Our agent, \methodname, consists of a vision-language planner and an agent harness, a runtime whose components can be swapped.
The planner interprets the request and writes the program; the harness calls vision tools to find candidate regions, inspects the most informative ones first by value of information, makes the segmentation more reliable through evidence verification and decision optimisation, and finally executes the program to return the answer together with its segmentation mask.
To evaluate this paradigm, we introduce \benchname, a whole-slide question-answering benchmark built from pixel-level annotations that scores both the answer and its visual evidence.
On \benchname, \methodname outperforms existing vision-language models and an agent that uses the same vision tools, and it improves the performance of different segmentation models.
It further generalises to unseen phrasings and request types and, with the planner kept frozen, transfers to other organs by adapting its vision tools.
\end{abstract}

\section{Introduction}
\label{sec:intro}

\begin{figure}[t]
  \centering
  \includegraphics[width=\linewidth]{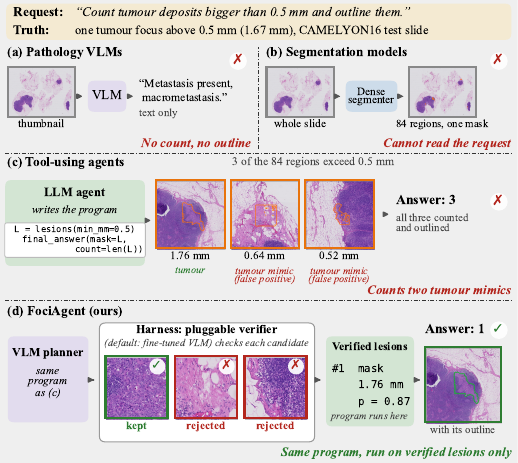}
  \caption{\textbf{One request, four approaches} (recorded outputs on a CAMELYON16 test slide). (a) A pathology VLM sees only a thumbnail and answers in text. (b) A segmentation model returns one fixed mask of 84 regions, whatever is asked. (c) A tool-using agent writes a correct program but runs it on that mask: three regions exceed 0.5\,mm, and two of them are \emph{tumour mimics}, benign tissue that the segmenter mistakes for tumour. (d) \methodname runs the same program on verified lesions: a pluggable verifier in its harness checks every candidate at high magnification, and the program can only count, measure and outline the lesions that survive.}
  \label{fig:teaser}
\end{figure}

Identifying, localising, measuring and analysing target regions in ultra-high-resolution images according to a natural-language request, and returning the masks that support each answer, is an important challenge for visual-language understanding and reasoning.
Unlike conventional image understanding, the task requires a model not only to understand the user's intent but also to discover fine-grained targets in a vast visual space and to measure and analyse them precisely.
Pathology whole-slide images (WSIs), digital scans of glass tissue slides, are a typical case: a single image can hold billions of pixels, while a target region may be only a few hundred micrometres across.
In the analysis of lymph-node metastasis, the spread of a tumour into a lymph node, for example, a model must follow different requests to localise lesions, measure their size, count them or determine their size class~\cite{amin2017ajcc,bejnordi2017diagnostic}, and return the result together with the region masks that support it.

Existing methods attack this task from different sides, and each leaves a gap.
Pathology vision-language models (VLMs)~\cite{lu2024pathchat,chen2025slidechat,xu2025lingshu,zhang2026pathor1} answer natural-language questions from patches, thumbnails or slide embeddings, and pathology agents~\cite{ghezloo2025pathfinder,lyu2025wsiagents,sun2025cpathagent,vaidya2026nova} add multi-scale viewing and exploration; held back by the coarse localisation of VLMs, however, they neither cover every lesion nor measure one.
Segmentation models~\cite{wang2016deep,liu2017detecting,vanrijthoven2021hooknet,chen2017rethinking} localise lesions at pixel level, but they output one fixed mask and cannot respond to a request.
Code-as-action agents~\cite{gupta2023visprog,suris2023vipergpt,wang2024codeact} bridge the two by calling a segmenter from a program, yet take its output at face value, so every segmentation error flows into the answer and a single false region turns a tumour-free node positive.
Finally, pathology question-answering benchmarks~\cite{he2020pathvqa,chen2024wsivqa} score only the text of an answer, not the tissue behind it.

Pathologists instead survey the slide, verify suspicious regions under higher magnification and measure only what they have confirmed.
In the same spirit, we propose a paradigm for whole-slide reasoning in which the answer is not generated from a slide representation but \emph{computed by a program from verified pixel-level evidence}, that is, from the masks of lesions that have been checked.

We realise this paradigm in \methodname, which pairs a VLM \emph{planner} with an agent \emph{harness}, the runtime that hosts vision tools, verification and decision rules as interchangeable components.
The planner turns a free-form request into an executable program~\cite{gupta2023visprog,suris2023vipergpt,wang2024codeact}, which closes the first two gaps: the request is read by a language model, while the measurement is made on pixels.
The harness closes the third. It proposes candidate lesions with vision tools, schedules inspection by value of information~\cite{howard1966information}, and settles the final lesion set with a pluggable \emph{verifier}, an expected-Dice objective~\cite{nowozin2014optimal} and risk-controlled edits~\cite{angelopoulos2024conformal}; each committed lesion carries its mask, area and largest diameter, so the program runs on objects it can rely on.

To evaluate this paradigm, and to close the fourth gap, we introduce \benchname, a whole-slide request benchmark derived from the pixel annotations of CAMELYON16 and CAMELYON17~\cite{bejnordi2017diagnostic,bandi2019camelyon17}, which scores both the answer and the mask behind it.
On \benchname, \methodname answers 74.5\% of requests correctly, ahead of pathology VLMs and of an agent with the same tools; it raises the Dice of a DeepLabV3 and a Phikon-v2 segmenter on the official CAMELYON16 test set by 12.9 and 9.2 points, and with the planner frozen it leads a code-as-action agent by 12 to 45 points on prostate, colorectal, breast and liver slides, largely because its programs execute reliably on the selected lesions.

Our contributions are:
\begin{itemize}
  \item \textbf{A paradigm for whole-slide visual reasoning}. To our knowledge, \methodname is the first VLM agent that turns free-form whole-slide requests, including unseen phrasings and request types, into executable programs over a verified lesion set, linking language understanding with pixel-level measurement.
  \item \textbf{A general, modular agent harness}. The harness combines pluggable vision tools, lesion verification and set-level decisions; it accepts different segmenters and, with the planner frozen, carries over to new organs given a lesion tool, a measurement API and a few examples.
  \item \textbf{A benchmark for pixel-grounded reasoning}. \benchname scores each answer together with its supporting mask, and its generator builds similar request sets for other organs.
\end{itemize}

\section{Related Work}
\label{sec:related_work}

\begin{table}[t]
\centering
\caption{\textbf{To our knowledge, \methodname is the only approach that answers free-form whole-slide requests with pixel-grounded answers.} \emph{Request}: accepts free-form requests; \emph{Grounded}: every answer comes with its pixels; \emph{WSI mask}: whole-slide segmentation; \emph{Tools}: calls vision tools; \emph{Budget}: plans where to inspect; \emph{Objective}: lesion decisions optimise an explicit slide-level objective.}
\label{tab:capabilities}
\footnotesize
\setlength{\tabcolsep}{2pt}
\resizebox{\linewidth}{!}{%
\begin{tabular}{lcccccc}
\toprule
Approach & Request & Grounded & WSI mask & Tools & Budget & Objective \\
\midrule
Dense segmenters~\cite{chen2017rethinking,vanrijthoven2021hooknet,isensee2021nnunet} & \xmark & \xmark & \cmark & \xmark & \xmark & \xmark \\
Promptable segmenters~\cite{ma2024medsam,liu2024wsisam,chen2026pathsegmentor} & \xmark & \xmark & \cmark & \xmark & \xmark & \xmark \\
Pathology VQA~\cite{he2020pathvqa,chen2024wsivqa,chen2025slidechat,lu2024pathchat} & \cmark & \xmark & \xmark & \xmark & \xmark & \xmark \\
Pathology agents~\cite{ghezloo2025pathfinder,lyu2025wsiagents,sun2025cpathagent,vaidya2026nova} & \cmark & \xmark & \xmark & \cmark & \xmark & \xmark \\
Reasoning segmentation~\cite{lai2024lisa} & \cmark & \cmark & \xmark & \xmark & \xmark & \xmark \\
Segmentation agents~\cite{zhu2025segagent,jiang2026ibisagent} & \cmark & \cmark & \xmark & \cmark & \xmark & \xmark \\
RL slide navigation~\cite{mohamad2026interactivewsi} & \xmark & \xmark & \cmark & \xmark & \cmark & \xmark \\
\midrule
\methodname (ours) & \cmark & \cmark & \cmark & \cmark & \cmark & \cmark \\
\bottomrule
\end{tabular}}
\end{table}

\paragraph{Pathology vision-language models and agents.}
Pathology VLMs learn visual understanding and question answering from image--text corpora and instructions~\cite{ikezogwo2023quilt,lu2024conch,seyfioglu2024quiltllava,lu2024pathchat,xu2025lingshu,zhang2026pathor1}, and slide-level models answer questions about a whole slide from its embedding or thumbnail~\cite{chen2024wsivqa,chen2025slidechat}.
Pathology agents go further, navigating the slide at several magnifications and calling tools~\cite{ghezloo2025pathfinder,lyu2025wsiagents,sun2025cpathagent,trost2026spark,chen2026pathagent}, while other methods read only selected regions to save computation~\cite{huang2026histoselect,ge2026pathctm,chen2026adaptivepath}.
Limited by the localisation of VLMs, they may miss lesions and give a wrong answer or, more subtly, a right answer for the wrong tissue, which answer-only benchmarks~\cite{he2020pathvqa,chen2024wsivqa} cannot detect.
\methodname couples language reasoning with pixel-level lesion analysis and is scored on the answer and its mask together (\cref{tab:capabilities}).

\paragraph{Segmentation models and agents.}
Whole-slide segmentation has long relied on dense networks applied in sliding windows~\cite{wang2016deep,liu2017detecting,vanrijthoven2021hooknet,yang2025mftrans,chen2017rethinking,isensee2021nnunet}, which now benefit from pathology foundation models as encoders~\cite{chen2024uni,xu2024gigapath,filiot2024phikonv2}.
Promptable models, from SAM to pathology variants such as PathoSAM and PathSegmentor, accept points, boxes or text~\cite{ravi2024sam2,ma2024medsam,liu2024wsisam,griebel2026pathosam,chen2026pathsegmentor}, yet their output is still a mask.
Reasoning-segmentation models~\cite{lai2024lisa} and segmentation agents~\cite{zhu2025segagent,he2026rsagent,ge2026progis,jiang2026ibisagent} add language reasoning or multi-turn interaction to refine a mask, but they work within one field of view and do not scale to a gigapixel slide; reinforcement-learned slide navigation~\cite{mohamad2026interactivewsi} reaches whole slides but remains a segmentation method that answers no request.
\methodname does not treat segmentation as the end task. It uses masks as pixel-level evidence on which a VLM-written program reasons.

\paragraph{Tool-using agents and decision making.}
Language and visual agents extend their reach by calling external tools~\cite{yao2023react,schick2023toolformer,shen2023hugginggpt}, and code-as-action agents compose tools flexibly by writing and executing programs~\cite{gupta2023visprog,suris2023vipergpt,wang2024codeact,roucher2025smolagents}.
Calling the right tool does not make its output reliable; \methodname adds lesion verification, value-of-information scheduling~\cite{howard1966information,bajcsy1988active,mnih2014ram} and set-level decisions~\cite{dinkelbach1967nonlinear,nowozin2014optimal,lipton2014thresholding} in a modular harness, and reasons over the verified pixels it produces.

\section{Method}
\label{sec:method}

\begin{figure*}[t]
  \centering
  \includegraphics[width=\textwidth]{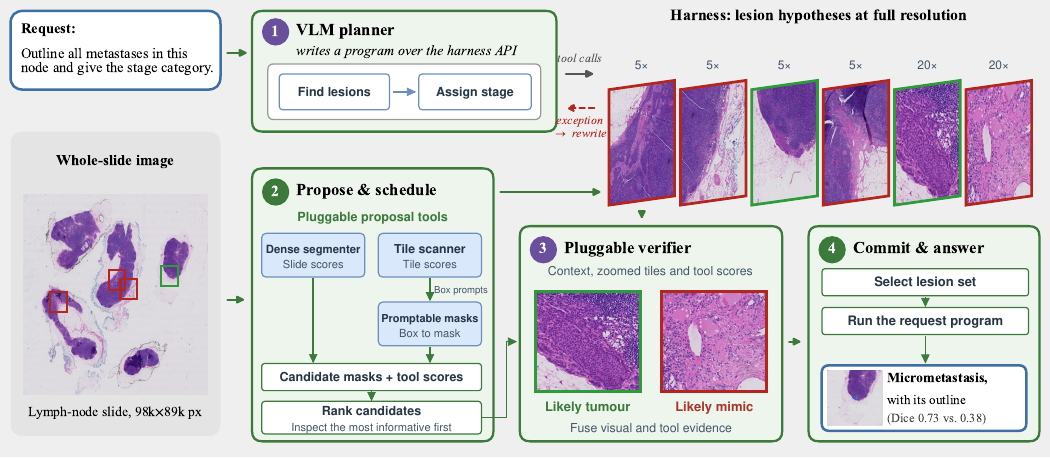}
  \caption{\textbf{Overview of \methodname.} \textcircled{\scriptsize 1} A VLM planner turns the request into an executable program and rewrites it if execution fails. \textcircled{\scriptsize 2} Pluggable tools propose masks and score them. The harness ranks the candidates for inspection within a view budget. \textcircled{\scriptsize 3} A pluggable verifier uses slide context, magnified tiles and tool scores to verify each scheduled candidate. \textcircled{\scriptsize 4} The harness selects the lesion set and runs the program to return the answer and supporting mask (CAMELYON16 test slide, with tumours in green and mimics in red).}
  \label{fig:overview}
\end{figure*}

Given a WSI and a request, \methodname returns an answer with its supporting mask (\cref{fig:overview}).
The planner turns the request into a program (\cref{sec:method_agent}); the harness proposes candidate lesions (\cref{sec:method_tools}), verifies them (\cref{sec:method_verifier}), selects the final set (\cref{sec:method_decision}) while scheduling inspection (\cref{sec:method_planning}), and executes the program on it (\cref{sec:method_execute}).

\subsection{Request-to-program planning}
\label{sec:method_agent}
Requests about one slide, to outline every metastasis, count the foci above a cut-off or name the size class of the largest~\cite{amin2017ajcc}, share the same evidence but call for different computations.
\methodname therefore represents each request as a program over a set of lesions: the VLM planner writes $\rho=\pi_{\text{plan}}(q)$ for a request $q$, in the spirit of visual programming~\cite{gupta2023visprog,suris2023vipergpt} and code-as-action agents~\cite{wang2024codeact,roucher2025smolagents}, conditioned on an API description and a few request--program pairs.
The harness exposes lesion-level measurement functions: \texttt{lesions(min\_mm)} returns the lesions above a size cut-off with their Feret diameters (the largest caliper width of a region), areas and confidences; \texttt{largest(min\_mm)}, \texttt{category($\cdot$)} and \texttt{is\_positive(intent)} measure the largest lesion, assign the size class and decide presence; and \texttt{final\_answer(mask, presence, category, size\_mm, count)} returns the answer with its supporting mask.
If execution raises an error, the message goes back to the planner, which rewrites the program, for at most two rounds~\cite{yao2023react,chen2024teaching}.
Every number is computed deterministically from verified lesions, never predicted by the VLM.

\subsection{Tool-based lesion proposals}
\label{sec:method_tools}
\label{sec:method_formulation}
Complementary vision tools turn whole-slide analysis into decisions about a manageable set of candidate regions; three are combined because a single segmenter both misses lesions and hallucinates them.

\emph{Dense segmenter.} A segmentation network, DeepLabV3~\cite{chen2017rethinking} by default, predicts a tumour probability map $P:\Omega\to[0,1]$ over the slide raster $\Omega$.
Connected components inside the tissue with $P\geq\tau$ become \textsc{base} candidates, which form the initial mask, and fainter components with $\tau/5\leq P<\tau$ become \textsc{extra} candidates, which keep lesions that the usual threshold would discard.
\emph{Foundation-model scanner.} A linear probe on Phikon-v2~\cite{filiot2024phikonv2} features scores every $224\times224$ tissue tile at 0.5\,\textmu m per pixel, giving localisation evidence independent of the segmenter.
\emph{Promptable segmenter.} For each high-scoring tile outside the segmenter's mask, SAM2.1~\cite{ravi2024sam2} prompted with the tile's box delineates the tissue as a further \textsc{extra} candidate; the scanner says where, and SAM2.1 says which pixels.

Together the tools yield candidates $\mathcal{H}=\{h_1,\dots,h_N\}$.
Each candidate $h_i$ has a mask $m_i\subseteq\Omega$ of area $a_i$, a type $k_i\in\{\textsc{base},\textsc{extra}\}$, the high-magnification tiles $V_i$ that cover it, and tool evidence $e_i$ (area, statistics of segmenter probability and scanner score, number of tiles and type).
The initial mask $M_0$ holds the \textsc{base} candidates that the scanner confirms on their tiles.
Every tool sits behind a fixed interface (a probability map, a tile score, a mask from a box prompt) and can be replaced by any model with the same output.

\subsection{Lesion verification}
\label{sec:method_verifier}
A candidate is not necessarily a lesion: segmenter probabilities alone mistake look-alike normal tissue for tumour and drop faint true lesions, so \methodname estimates each candidate's reliability from two sources.

\paragraph{Calibrated tool confidence.}
A gradient-boosted tree ensemble~\cite{friedman2001greedy} maps the evidence $e_i$ to a score, which area-weighted isotonic regression~\cite{zadrozny2002transforming} calibrates into a tool confidence $p^0_i$.
Training labels come from the ground-truth mask $G$ as $y_i=\mathbb{1}\!\left[|m_i\cap G|\ge\tfrac12|m_i|\right]$, and fitting is cross-validated by slide, so every training region also receives an out-of-fold confidence.

\paragraph{Multi-scale visual verification.}
The tool confidence summarises statistics over a region but never looks at its tissue.
Following how pathologists change magnification, the verifier $\pi$ receives an observation $x_i$ made of a low-magnification context (a square of side $\max(1.5\,\ell_i,1\,\text{mm})$ around the region, with $\ell_i$ its longest side, rendered at $256\times256$ pixels with the region outlined), up to three high-magnification $224\times224$ tiles from $V_i$, and the evidence $e_i$ and confidence $p^0_i$ written as text.
The verifier is a pluggable component of the harness; by default it is a VLM asked whether the outlined region is mostly metastatic tumour, and rather than parsing free text we read its evidence from the answer distribution,
\begin{equation}
  z_i \;=\; \log \pi(\texttt{Yes}\mid x_i) - \log \pi(\texttt{No}\mid x_i).
  \label{eq:vlm_logit}
\end{equation}
We fine-tune Qwen3-VL-8B~\cite{bai2025qwen3vl} with LoRA~\cite{hu2022lora,dettmers2023qlora} on prompts built from training slides with the labels $y_i$ and the out-of-fold confidences $p^0_i$, so that it learns when to agree with the tools and when to overrule them; extra tile-level prompts teach recognition at the scale of cells, with no annotation beyond the pixel masks.

\paragraph{Evidence fusion.}
The two sources are complementary, and \methodname combines them in log-odds space,
\begin{equation}
  p_i \;=\; \sigma\!\big(w_0\,\operatorname{logit}p^0_i + w_1\,z_i + w_2\big),
  \label{eq:fusion}
\end{equation}
a stacked combination~\cite{wolpert1992stacked} whose weights are fitted by logistic regression on held-out validation slides; candidates that are not inspected keep $p_i=p^0_i$.
A new segmenter is plugged in by refitting $\tau$ and the three weights, with its numbers removed from the verifier prompt and no VLM retraining; the verifier itself can be replaced by any model that scores lesions.

\subsection{Set-level lesion selection}
\label{sec:method_decision}
A good segmentation depends on the lesion set as a whole, not on each confidence $p_i$ in isolation, so \methodname optimises a slide-level objective.
Starting from $M_0$, a \textsc{base} region may be kept or deleted and an \textsc{extra} region may be added or skipped; with $\mathcal{D}$ and $\mathcal{A}$ the deleted and added regions, the output mask is
\begin{equation}
  M \;=\; \Big(M_0 \setminus \bigcup_{i\in\mathcal{D}} m_i\Big)\;\cup\;\bigcup_{i\in\mathcal{A}} m_i .
  \label{eq:mask}
\end{equation}
Boundaries come from the tools; the harness decides which regions are tumour.

\paragraph{Slide-level objective.}
Dice couples all regions of a slide, so a fixed threshold is not optimal.
Treating regions as disjoint (segmenter components are disjoint by construction, as are scanner proposals; their rare overlaps are counted twice in the surrogate) and each as entirely tumour or not, the expected Dice of keeping a set $S$ is approximated by the plug-in surrogate
\begin{equation}
  \widehat{D}(S) \;=\; \frac{2\sum_{i\in S} p_i a_i}{\sum_{i\in S} a_i + \sum_{j} p_j a_j}.
  \label{eq:edice}
\end{equation}
Maximising this ratio is a fractional program~\cite{dinkelbach1967nonlinear,nowozin2014optimal,lipton2014thresholding}: for a fixed $\lambda$, the linearised objective $\sum_{i\in S}a_i(2p_i-\lambda)$ is maximised by keeping every region with $p_i>\lambda/2$, and iterating $\lambda\leftarrow\widehat{D}(S_\lambda)$ reaches the optimum $\lambda^\star$ in a few steps because $\widehat{D}$ never decreases.
The threshold $\lambda^\star/2$ therefore adapts to each slide: a doubtful region is cheap to keep on a slide with much tumour and expensive on a nearly negative one.

\paragraph{Risk-controlled edits.}
Deleting a true metastasis or adding a false region costs more than its effect on Dice suggests, so the harness edits the mask only when the confidence is decisive:
\begin{equation}
  \begin{aligned}
  \textsc{base}&:\ \text{delete iff } p_i<\min(\lambda^\star/2,\hat t),\\
  \textsc{extra}&:\ \text{add iff } p_i>\max(\lambda^\star/2,\hat s).
  \end{aligned}
  \label{eq:actions}
\end{equation}
The guards are calibrated by conformal risk control~\cite{angelopoulos2024conformal,vovk2005algorithmic} on training slides with out-of-fold tool confidences: $\hat t$ is the largest threshold whose conformal bound on the fraction of tumour area deleted is at most $\alpha$, and $\hat s$ the smallest whose bound on the false-positive area added (relative to the larger of the initial and true tumour area) is at most $\alpha$.
With $n$ slides and per-slide losses $L_j(t)$, the bound $\tfrac{1}{n+1}\big(\sum_j L_j(t)+1\big)$ controls the expected loss of decisions on the tool confidence for a new exchangeable slide; on fused confidences and across hospitals the guards are empirical safeguards.

\subsection{Value-of-information inspection}
\label{sec:method_planning}
Verification at high magnification is the most expensive step, so, following active perception~\cite{bajcsy1988active,mnih2014ram} and value-of-information theory~\cite{howard1966information}, \methodname spends it where it can change the objective most.
Scheduling happens before verification, so it uses the tool confidences $p^0_i$, for which solving \cref{eq:edice} gives $\lambda^\star_0$.
Under the linearised objective, region $i$ currently contributes $\max\{0,a_i(2p^0_i-\lambda^\star_0)\}$; if an inspection revealed its label, the harness would keep it exactly when it is tumour, with expected contribution $p^0_i a_i(2-\lambda^\star_0)$.
The difference is the expected value of perfect information,
\begin{equation}
  \mathrm{VOI}_i \;=\; a_i\,\min\!\big\{p^0_i(2-\lambda^\star_0),\ \lambda^\star_0(1-p^0_i)\big\},
  \label{eq:voi}
\end{equation}
a closed-form priority, largest for large regions near the slide's threshold and zero for regions the tools already settle, that needs no model of the verifier's errors.
An inspection is charged $c_i=|V_i|+1$ views, the context and every covering tile (the verifier reads up to three); given a budget $B$, regions are selected greedily by $\mathrm{VOI}_i/c_i$, and $B=\infty$ inspects every non-empty candidate.
After verification, \cref{eq:edice} is solved again with the fused confidences and \cref{eq:actions} gives the final lesion set; the budget trades computation for accuracy (\cref{sec:exp_analysis}).

\subsection{Pixel-grounded execution}
\label{sec:method_execute}
The final lesion set is $\mathcal{L}=\{l_1,\dots,l_K\}$, where each lesion $l_k=(m_k,a_k,d_k,p_k)$ holds its mask, its area, its Feret diameter and its verified confidence, with area and diameter computed from the mask and the slide's pixel size.
The harness executes the planner's program on this set and returns the answer $A$ together with its evidence mask $M_q$,
\begin{equation}
  (A, M_q) \;=\; \operatorname{Execute}(\rho, \mathcal{L}).
  \label{eq:execute}
\end{equation}
Programs compose measurement, filtering, counting and branching; counting lesions larger than $\delta$, for example, keeps $\mathcal{L}_q=\{l_k\in\mathcal{L}: d_k>\delta\}$ and returns $A=|\mathcal{L}_q|$ with $M_q=\bigcup_{l_k\in\mathcal{L}_q}m_k$.
The answer and its pixels come from one program, and lesions verified once per slide are shared by all requests, which keeps measurements, counts and masks consistent.

\paragraph{Intent-aware presence.}
Presence questions carry different risks for different users: to \emph{rule out} metastasis, a missed lesion is costly, whereas to \emph{confirm} it before reporting a node as positive, a false alarm is.
With intent-dependent costs $c_{\text{FP}}$ and $c_{\text{FN}}$ (ratios $1{:}4$, $1{:}1$ and $4{:}1$ for rule out, neutral and confirm), \texttt{is\_positive(intent)} compares the confidence of the strongest committed lesion, which it returns as evidence, with
\begin{equation}
  t_{\text{intent}} \;=\; c_{\text{FP}}/(c_{\text{FP}}+c_{\text{FN}}),
  \label{eq:intent}
\end{equation}
the Bayes decision rule when the strongest lesion decides the node.

\section{Experiments}
\label{sec:experiments}

We test whether reasoning over verified evidence answers requests more accurately and generalises to unseen requests (\cref{sec:exp_main,sec:exp_unseen}), whether the harness carries over to other segmenters, hospitals and organs (\cref{sec:exp_general}), and what each component adds (\cref{sec:exp_analysis}).

\subsection{Experimental setup}
\label{sec:exp_setup}

\paragraph{Datasets.}
CAMELYON16~\cite{bejnordi2017diagnostic} and CAMELYON17~\cite{bandi2019camelyon17} annotate lymph-node metastases at pixel level, so both answers and masks can be scored.
The held-out test set has 24 CAMELYON16 slides (14 with tumour, 10 tumour-free) and 15 CAMELYON17 slides from five hospitals, a shift in hospital and scanner; for segmentation we also use the official CAMELYON16 test set (48 tumour and 80 tumour-free slides; test\_114 is excluded for incomplete annotation).
Prostate (PANDA~\cite{bulten2022panda}), colorectal (IMP-CRS-2024~\cite{neto2024impcrs}), breast (BRACS~\cite{brancati2022bracs}) and liver (PAIP 2019~\cite{kim2021paip}) slides test transfer to other tissues, lesions and tasks.
All lymph-node tools, the verifier and the fusion weights are fitted on CAMELYON16 training slides and design choices were made on 20 separate development slides; evaluation slides are disjoint from both, and each test cohort was evaluated once.

\paragraph{\benchname benchmark.}
\benchname links each request to lesion masks and covers seven request types (\cref{tab:requests}): segmenting all metastases; filtered segmentation (lesions above 0.5, 1 or 2\,mm); presence under a neutral, rule-out or confirm intent; the size class of the largest lesion; its size; counts above a cut-off; and compositional requests that branch on the slide's content or combine a mask with a measurement.
The size classes follow the AJCC staging standard~\cite{amin2017ajcc}: isolated tumour cells (ITC, at most 0.2\,mm), micrometastasis (up to 2\,mm) and macrometastasis (above 2\,mm).
Each type has two seed phrasings, shown to the planner as examples, and two held-out phrasings it never sees; the test set holds 546 requests on 39 slides, one seed and one held-out phrasing per type and slide.
Ground truth is computed from the pixel annotations with the same Feret-diameter measurement for every method, using size alone (the 200-cell criterion for ITC is not applied), so no answer is written by hand.

\paragraph{Metrics.}
A request is correct only if every part is: classes and counts must match, a size must lie within $\max(15\%, 0.2\,\text{mm})$ of the truth, and a requested mask must reach Dice $\geq0.5$.
For the evidence itself we report slide-mean Dice over tumour slides~\cite{milletari2016vnet} and false positives on tumour-free slides; confidence intervals are paired slide-level bootstrap intervals (10{,}000 resamples).

\paragraph{Baselines.}
\emph{Vision-language models}: the general Qwen3-VL-8B~\cite{bai2025qwen3vl}, the medical Lingshu-7B~\cite{xu2025lingshu} and the pathology reasoning model Patho-R1-7B~\cite{zhang2026pathor1} answer each request from the slide thumbnail.
\emph{Segmentation models and agents}: ResNet18-FCN~\cite{he2016resnet,long2015fcn} and DeepLabV3~\cite{chen2017rethinking} trained on the same data, Phikon-v2 and UNI2-h foundation-model segmenters, the text-promptable PathSegmentor~\cite{chen2026pathsegmentor} (prompt ``metastatic tumour'') in sliding windows, and the multi-turn segmentation agent IBISAgent~\cite{jiang2026ibisagent} with its released weights and settings on its native 1024-pixel tiles.
\emph{Tool-using agents}: a \emph{code agent} uses the same planner, API and dense segmenter as \methodname but runs the program directly on the segmenter's lesions (at a Dice-optimal threshold chosen on held-out slides), as tool-using pathology agents such as NOVA~\cite{vaidya2026nova} do, isolating the contribution of verification and selection.
To compare verifiers, we also swap ours for the three VLMs without fine-tuning, with the same inputs and refitted fusion weights.

\paragraph{Implementation.}
Planner and verifier share one Qwen3-VL-8B backbone: the planner uses the instruction-tuned weights, greedy decoding and 14 examples; the verifier adds a LoRA adapter (rank 16, $\alpha=32$, one epoch) trained on 10{,}186 region and 8{,}000 tile prompts from 78 CAMELYON16 training slides in 85 minutes on two GPUs.
Fusion weights are fitted on 8 further slides and the guards use $\alpha=0.05$; by default every candidate is inspected ($B=\infty$), in about 3 minutes per slide on one GPU (28\,s of verification; segmenter map precomputed).

\subsection{Pixel-grounded whole-slide reasoning}
\label{sec:exp_main}

\begin{table*}[t]
\centering
\caption{\textbf{Results on \benchname} (CAMELYON16 + CAMELYON17 test, 546 requests on 39 slides). Accuracy per request type. \emph{Held-out}: phrasings never shown to the planner; \emph{Sens./Spec.}: presence answers on tumour and tumour-free slides; \emph{Size err.}: mean absolute error of the largest-lesion size (mm). Thumbnail VLMs cannot return masks or counts (--); their mask requests count as correct only on tumour-free slides.}
\label{tab:requests}
\small
\setlength{\tabcolsep}{2.5pt}
\resizebox{\textwidth}{!}{%
\begin{tabular}{lccccccccccc}
\toprule
Method & Seg. & Filt. seg. & Presence & Size class & Size & Count & Comp. & \textbf{All} & Held-out & Sens./Spec. & Size err.$\downarrow$ \\
\midrule
Patho-R1-7B~\cite{zhang2026pathor1} (thumbnail) & -- & -- & 0.333 & 0.000 & 0.000 & -- & 0.000 & 0.176 & 0.176 & 0.45/0.70 & 4.50 \\
Lingshu-7B~\cite{xu2025lingshu} (thumbnail) & -- & -- & 0.692 & 0.359 & 0.026 & -- & 0.115 & 0.299 & 0.282 & 0.93/0.00 & 10.75 \\
Qwen3-VL-8B~\cite{bai2025qwen3vl} (thumbnail) & -- & -- & 0.744 & 0.308 & 0.321 & -- & 0.231 & 0.357 & 0.366 & 1.00/0.00 & 2.09 \\
Code agent + DeepLabV3~\cite{chen2017rethinking} & \snd{0.513} & \snd{0.897} & \fst{0.795} & \snd{0.667} & \snd{0.551} & \snd{0.756} & \snd{0.564} & \snd{0.678} & \snd{0.681} & 1.00/0.20 & \snd{0.41} \\
\midrule
\oursrow \methodname & \fst{0.641} & \fst{0.923} & \fst{0.795} & \fst{0.718} & \fst{0.615} & \fst{0.859} & \fst{0.667} & \fst{0.745} & \fst{0.751} & 0.86/0.60 & \fst{0.33} \\
\bottomrule
\end{tabular}}
\end{table*}

\begin{table*}[t]
\centering
\caption{\textbf{Segmentation under a common protocol.} Dice: slide mean over tumour slides (held-out: 14 CAMELYON16 + 15 CAMELYON17; official test: 48). FP: false-positive regions and area per tumour-free slide (held-out: 10; official: 80). All methods see the same slides and tissue masks. Off-the-shelf VLMs run as verifiers in our harness; \methodname rows name the plugged-in segmenter. $^\dagger$4 of 14 tumour slides (1.7\,h per slide).}
\label{tab:main}
\small
\setlength{\tabcolsep}{3.6pt}
\resizebox{\textwidth}{!}{%
\begin{tabular}{llcccccccc}
\toprule
 & & \multicolumn{5}{c}{Held-out} & \multicolumn{3}{c}{Official CAMELYON16 test} \\
\cmidrule(lr){3-7}\cmidrule(lr){8-10}
Type & Method & C16 Dice & C17 Dice & All Dice & FP reg.$\downarrow$ & FP mm$^2\downarrow$ & Dice & FP reg.$\downarrow$ & FP mm$^2\downarrow$ \\
\midrule
 & ResNet18-FCN~\cite{he2016resnet,long2015fcn} & 0.584 & 0.372 & 0.474 & -- & -- & -- & -- & -- \\
\multirow{-2}{*}{Dense segmenter (CNN)} & DeepLabV3~\cite{chen2017rethinking} & 0.671 & 0.436 & 0.549 & 29.4 & 0.557 & 0.553 & 33.4 & 0.290 \\
\midrule
 & Phikon-v2~\cite{filiot2024phikonv2} + decoder & 0.569 & 0.370 & 0.466 & 163.1 & 0.345 & 0.613 & 97.0 & \snd{0.142} \\
\multirow{-2}{*}{Foundation-model segmenter} & UNI2-h~\cite{chen2024uni} + UPerNet & 0.731 & 0.544 & 0.634 & 79.6 & \snd{0.055} & -- & -- & -- \\
\midrule
Text-promptable segmentation & PathSegmentor~\cite{chen2026pathsegmentor} & 0.393 & 0.324 & 0.357 & -- & -- & -- & -- & -- \\
Segmentation agent & IBISAgent$^\dagger$~\cite{jiang2026ibisagent} & 0.002 & -- & -- & -- & -- & -- & -- & -- \\
\midrule
 & Patho-R1-7B~\cite{zhang2026pathor1} & 0.712 & 0.545 & 0.626 & -- & -- & -- & -- & -- \\
 & Lingshu-7B~\cite{xu2025lingshu} & 0.690 & 0.534 & 0.609 & -- & -- & -- & -- & -- \\
\multirow{-3}{*}{Off-the-shelf VLM verifier} & Qwen3-VL-8B~\cite{bai2025qwen3vl} & 0.712 & 0.546 & 0.626 & -- & -- & -- & -- & -- \\
\midrule
\oursrow & \methodname, DeepLabV3 & \snd{0.749} & \snd{0.557} & \snd{0.649} & \fst{4.3} & 0.247 & \snd{0.682} & \fst{4.0} & 0.157 \\
\oursrow & \methodname, Phikon-v2 & 0.684 & 0.503 & 0.591 & 23.3 & 0.158 & \fst{0.705} & \snd{9.4} & \fst{0.036} \\
\oursrow \multirow{-3}{*}{Ours} & \methodname, UNI2-h & \fst{0.768} & \fst{0.696} & \fst{0.731} & \snd{20.3} & \fst{0.019} & -- & -- & -- \\
\bottomrule
\end{tabular}}
\end{table*}

\paragraph{Whole-slide reasoning.}
VLMs that read the slide as a thumbnail cannot answer requests that need localisation or measurement: they call almost every node positive and misjudge lesion sizes by millimetres (\cref{tab:requests}).
A segmenter and a measurement program close most of this gap, but the code agent's false regions still corrupt its counts, size classes and presence answers.
\methodname runs the same kind of program on verified lesions and is the best or tied-best method on every request type, with a significant margin over the code agent (paired 95\% CI [$+1.1$, $+13.4$] points) that is largest where the answer depends on rejecting tumour mimics, in segmentation, counting and compositional requests: calling pixel-level tools is not enough without verifying their output.

\begin{figure}[t]
  \centering
  \includegraphics[width=\linewidth]{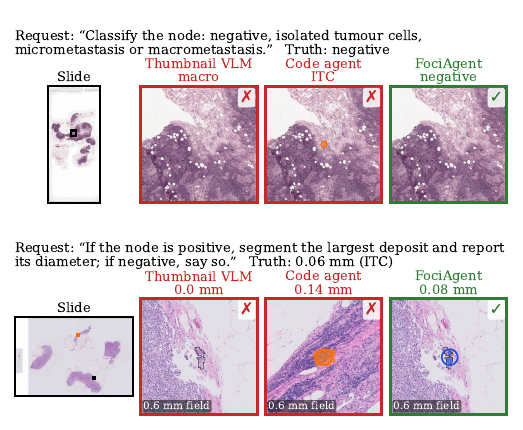}
  \caption{\textbf{Answers and the lesions behind them} (CAMELYON test slides). Blue: returned lesions overlapping the ground truth (black outline); orange, circled: false positives behind an answer. Row 2: each panel zooms on the lesion behind its answer (0.6\,mm field).}
  \label{fig:requests}
\end{figure}

\paragraph{Reliability of the pixel evidence.}
The masks behind these answers are also the most accurate and leave the fewest false regions on tumour-free slides (\cref{tab:main}), so better answers go together with better evidence.
In \cref{fig:requests}, one false region makes the code agent report tumour cells on a tumour-free node, and another replaces a 0.06\,mm cluster: a correct program fails on wrong input.
IBISAgent fails already on single tiles, where its own clicks erode Dice from 0.44 to 0.07.
Presence answers also follow the intent (\cref{fig:analysis}a): full sensitivity under rule-out, higher specificity under confirm, whereas the code agent calls most tumour-free nodes positive under every intent.

\subsection{Generalisation to unseen requests}
\label{sec:exp_unseen}
Writing programs frees \methodname from templates: it answers 74.5\% of 819 paraphrases written after it was frozen, against 33.5\% for a rule-based parser built from the template phrasings.
Programs also compose existing functions into new tasks: on five request types absent from the planner's examples, such as the second-largest lesion or lesions between two sizes (390 requests), \methodname answers 59.5\% against 49.2\% for the code agent (paired 95\% CI [$+3.6$, $+17.4$]).

\subsection{Generality of the agent harness}
\label{sec:exp_general}

\begin{table*}[t]
\centering
\caption{\textbf{One agent across hospitals and organs.} Requests answered correctly with the same frozen planner; a new organ changes only the lesion tool, measurement API, seed examples and selection calibration. Thumbnail VLM: best of three. Tool only: same harness and program without VLM verification (further organs: also without calibrated selection). Unseen hospitals: CAMELYON17 hospitals without training data. Clinical endpoint: \methodname / code agent. ISUP: a five-level grade of prostate cancer; $\kappa$: agreement with the reference grade.}
\label{tab:organs}
\footnotesize
\setlength{\tabcolsep}{3pt}
\resizebox{\textwidth}{!}{%
\begin{tabular}{llccccccl}
\toprule
 & & & \multicolumn{4}{c}{Requests answered correctly} & \multicolumn{2}{c}{Clinical endpoint} \\
\cmidrule(lr){4-7}\cmidrule(lr){8-9}
Setting (test slides) & Measurements in the API & Types & Thumbnail VLM & Code agent & Tool only & \methodname & Ours / code & \\
\midrule
Lymph node, CAMELYON16/17 (39) & lesion size, count, size class & 7 & 0.357 & 0.678 & 0.694 & \fst{0.745} & 0.72 / 0.67 & size-class acc. \\
Lymph node, unseen hospitals (285) & presence, size class & 2 & 0.333 & 0.358 & 0.549 & \fst{0.552} & 0.913 / 0.815 & node AUC \\
Prostate, PANDA (400) & cancer extent, Gleason patterns, ISUP grade & 7 & 0.319 & 0.579 & 0.645 & \fst{0.703} & 0.816 / 0.812 & ISUP $\kappa$ \\
Colorectum, IMP-CRS-2024 (400) & lesion presence, most severe grade & 3 & 0.219 & 0.504 & \fst{0.952} & \fst{0.952} & 0.897 / 0.889 & grade acc. \\
Breast, BRACS (86) & lesion presence, most severe lesion group & 3 & 0.155 & 0.445 & \fst{0.760} & \fst{0.760} & 0.721 / 0.689 & group acc. \\
Liver, PAIP 2019 (15) & tumour extent, largest diameter, focality, outline & 4 & 0.238 & 0.550 & 0.800 & \fst{0.867} & 0.933 / 0.133 & diameter acc. \\
\bottomrule
\end{tabular}}
\end{table*}

\paragraph{Different segmenters.}
Each segmenter is plugged in by refitting its threshold and three fusion weights on eight slides, without VLM retraining, and the harness improves every one on every held-out cohort (all paired 95\% CIs exclude zero; \cref{tab:main}).
The same holds on the official CAMELYON16 test set, where the false-positive area of DeepLabV3 and Phikon-v2 falls by 46\% and 75\%, and the strongest segmenter gives the strongest agent: the harness repairs a tool's output and profits from a better tool.

\paragraph{Different hospitals.}
On 285 CAMELYON17 nodes from three hospitals without training data (seen only among development slides), scored against official slide-level classes (\cref{tab:organs}),
\methodname answers the most presence and size-class requests correctly (paired 95\% CIs exclude zero) and ranks metastatic nodes best; most of its lead over the code agent comes from the harness, while the verifier mainly sharpens the ranking (AUC 0.893 without it).

\paragraph{Different organs.}
Four further organs pose questions about other measurements (\cref{tab:organs}), from Gleason patterns, the growth patterns used to grade prostate cancer, in needle biopsies to the focality (one or several tumours) of surgically removed liver tissue.
With the planner frozen, each organ receives a lesion tool on UNI~\cite{chen2024uni} features, a measurement API, seed examples and a lesion selection calibrated per request family on its validation slides (the VLM verifier is not retrained; liver regions use a UNI-based verifier); requests come from the \benchname generator, and each organ was tested once after development.
\methodname answers the most requests correctly on every organ (all paired 95\% CIs against the code agent exclude zero).
On colorectal and breast slides the selected lesions coincide with the tool's, so the gain comes from executing the request (the code agent often answers a grade when asked whether a lesion is present); on prostate and liver slides, verification and calibrated selection add 6 to 7 points over the tool alone.

\subsection{Ablations and analysis}
\label{sec:exp_analysis}

\begin{table}[t]
\centering
\caption{\textbf{Assembling the agent} (\benchname accuracy). \emph{Seed}: worked examples. Without the harness, the tools return the segmenter's lesions; without the planner, the VLM answers directly from the verified lesions.}
\label{tab:ablation}
\small
\setlength{\tabcolsep}{3.5pt}
\begin{tabular}{cccccc}
\toprule
Planner & Seed & Harness & Verifier & All & Held-out \\
\midrule
 & & & & 0.357 & 0.366 \\
\cmark & \cmark & & & 0.678 & 0.681 \\
\cmark & \cmark & \cmark & & 0.694 & 0.678 \\
 & & \cmark & \cmark & 0.621 & -- \\
\cmark & & \cmark & \cmark & 0.667 & 0.707 \\
\oursrow \cmark & \cmark & \cmark & \cmark & \fst{0.745} & \fst{0.751} \\
\bottomrule
\end{tabular}
\end{table}

\paragraph{The whole framework.}
Every step in \cref{tab:ablation} adds overall accuracy. Planning with tools brings the largest jump, while the harness pays off mostly together with the verifier: without it, the harness misses a third of the metastatic nodes in presence questions.
Removing the planner hurts even when the VLM sees the verified lesions, and removing only its examples hurts less: planning and reliable evidence complement each other.

\begin{figure}[t]
  \centering
  \includegraphics[width=\linewidth]{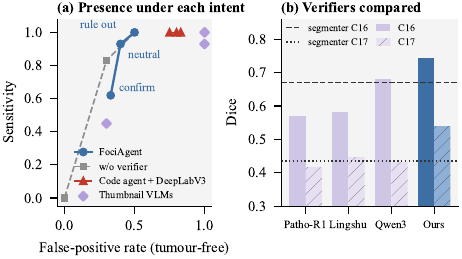}
  \caption{\textbf{(a) Presence follows the user's intent} (test slides, three intents). \textbf{(b) Verifiers compared}: test Dice when each VLM alone judges every candidate in the same harness; lines: the dense segmenter.}
  \label{fig:analysis}
\end{figure}

\paragraph{Verification.}
Inside the same harness, off-the-shelf general, medical and pathology VLMs judge candidates barely better than the dense segmenter, whereas the verifier trained with lesion-level supervision is far ahead on both cohorts (\cref{fig:analysis}b).
Fused with the tool confidence, it improves on the segmenter in all five CAMELYON17 hospitals and lowers the calibration error (ECE) of region confidences from 0.084 to 0.031.
Verification stays probabilistic, trading some isolated-tumour-cell recall (0.74 to 0.64) for far fewer false regions. A foundation-model classifier trained with the same supervision verifies on par: the verifier is a replaceable component, and a VLM, which can also plan, lets one model fill both roles.
Within the harness, the verifier halves false regions, fusion prevents over-calling and the selection rules keep small lesions; value-of-information scheduling matches exhaustive inspection with about 30 VLM calls per slide.

\section{Conclusion}
\label{sec:conclusion}
This paper studied how to reason accurately, and with visual evidence, over whole-slide images of billions of pixels.
To this end, \methodname turns a natural-language request into an executable program and runs it on verified pixel-level evidence; our experiments confirm the benefits of this paradigm in accuracy, in generalisation to unseen requests and in transfer across organs.
Its central idea is that reliable visual reasoning should rest on verified visual evidence rather than on answers a model generates directly.
Segmentation then stops being the end point of visual analysis and becomes the foundation for many reasoning tasks.
We hope this paradigm moves visual agents from generating answers to reasoning over verifiable evidence, and opens new directions for understanding other images of extreme resolution.

{
    \small
    \bibliographystyle{ieeenat_fullname}
    \bibliography{main}

\begin{thebibliography}{70}
\providecommand{\natexlab}[1]{#1}
\providecommand{\url}[1]{\texttt{#1}}
\expandafter\ifx\csname urlstyle\endcsname\relax
  \providecommand{\doi}[1]{doi: #1}\else
  \providecommand{\doi}{doi: \begingroup \urlstyle{rm}\Url}\fi

\bibitem[Amin et~al.(2017)Amin, Edge, Greene, et~al.]{amin2017ajcc}
Mahul~B. Amin, Stephen~B. Edge, Frederick~L. Greene, et~al.
\newblock \emph{{AJCC} Cancer Staging Manual}.
\newblock Springer, 8 edition, 2017.

\bibitem[Angelopoulos et~al.(2024)Angelopoulos, Bates, Fisch, Lei, and Schuster]{angelopoulos2024conformal}
Anastasios~N. Angelopoulos, Stephen Bates, Adam Fisch, Lihua Lei, and Tal Schuster.
\newblock Conformal risk control.
\newblock In \emph{International Conference on Learning Representations}, 2024.

\bibitem[Bai et~al.(2025)Bai, Cai, Chen, et~al.]{bai2025qwen3vl}
S Bai, Y Cai, R Chen, et~al.
\newblock {Qwen3-VL} technical report, 2025.

\bibitem[Bajcsy(1988)]{bajcsy1988active}
Ruzena Bajcsy.
\newblock Active perception.
\newblock \emph{Proceedings of the IEEE}, 76\penalty0 (8):\penalty0 966--1005, 1988.

\bibitem[B{\'a}ndi et~al.(2019)B{\'a}ndi, Geessink, Manson, et~al.]{bandi2019camelyon17}
P{\'e}ter B{\'a}ndi, Oscar Geessink, Quirine Manson, et~al.
\newblock From detection of individual metastases to classification of lymph node status at the patient level: The {CAMELYON17} challenge.
\newblock \emph{IEEE Transactions on Medical Imaging}, 38\penalty0 (2):\penalty0 550--560, 2019.

\bibitem[Brancati et~al.(2022)Brancati, Anniciello, Pati, et~al.]{brancati2022bracs}
Nadia Brancati, Anna~Maria Anniciello, Pushpak Pati, et~al.
\newblock {BRACS}: A dataset for {BR}e{A}st carcinoma subtyping in {H\&E} histology images.
\newblock \emph{Database}, 2022:\penalty0 baac093, 2022.

\bibitem[Bulten et~al.(2022)Bulten, Kartasalo, Chen, et~al.]{bulten2022panda}
Wouter Bulten, Kimmo Kartasalo, Po-Hsuan~Cameron Chen, et~al.
\newblock Artificial intelligence for diagnosis and {G}leason grading of prostate cancer: the {PANDA} challenge.
\newblock \emph{Nature Medicine}, 28\penalty0 (1):\penalty0 154--163, 2022.

\bibitem[Chen et~al.(2025{\natexlab{a}})Chen, Cai, Wang, Huang, Jiang, Huang, Wang, and Zhang]{chen2026pathagent}
Jingyun Chen, Linghan Cai, Zhikang Wang, Yi Huang, Songhan Jiang, Shenjin Huang, Hongpeng Wang, and Yongbing Zhang.
\newblock Toward interpretable analysis of whole-slide pathology images via large language model-based agentic reasoning.
\newblock \emph{arXiv preprint arXiv:2511.17052}, 2025{\natexlab{a}}.

\bibitem[Chen et~al.(2026{\natexlab{a}})Chen, Liu, Cai, Jiang, Huang, Wang, Yu, and Zhang]{chen2026adaptivepath}
Jingyun Chen, Fengchun Liu, Linghan Cai, Songhan Jiang, Shenjin Huang, Hongpeng Wang, Lequan Yu, and Yongbing Zhang.
\newblock Agentic visual reasoning in whole-slide pathology images via active perception, 2026{\natexlab{a}}.
\newblock arXiv preprint arXiv:2608.08648.

\bibitem[Chen et~al.(2017)Chen, Papandreou, Schroff, and Adam]{chen2017rethinking}
Liang-Chieh Chen, George Papandreou, Florian Schroff, and Hartwig Adam.
\newblock Rethinking atrous convolution for semantic image segmentation.
\newblock \emph{arXiv preprint arXiv:1706.05587}, 2017.

\bibitem[Chen et~al.(2024{\natexlab{a}})Chen, Zhu, Zheng, Li, and Yang]{chen2024wsivqa}
Pingyi Chen, Chenglu Zhu, Sunyi Zheng, Honglin Li, and Lin Yang.
\newblock {WSI-VQA}: Interpreting whole slide images by generative visual question answering.
\newblock In \emph{European Conference on Computer Vision (ECCV)}, 2024{\natexlab{a}}.

\bibitem[Chen et~al.(2024{\natexlab{b}})Chen, Ding, Lu, Williamson, Jaume, Chen, Zhang, Shao, Song, Shaban, et~al.]{chen2024uni}
Richard~J. Chen, Tong Ding, Ming~Y. Lu, Drew F.~K. Williamson, Guillaume Jaume, Bowen Chen, Andrew Zhang, Daniel Shao, Andrew~H. Song, Muhammad Shaban, et~al.
\newblock Towards a general-purpose foundation model for computational pathology.
\newblock \emph{Nature Medicine}, 30:\penalty0 850--862, 2024{\natexlab{b}}.

\bibitem[Chen et~al.(2024{\natexlab{c}})Chen, Lin, Sch{\"a}rli, and Zhou]{chen2024teaching}
Xinyun Chen, Maxwell Lin, Nathanael Sch{\"a}rli, and Denny Zhou.
\newblock Teaching large language models to self-debug.
\newblock In \emph{International Conference on Learning Representations (ICLR)}, 2024{\natexlab{c}}.

\bibitem[Chen et~al.(2025{\natexlab{b}})Chen, Wang, Ji, Li, Ye, Li, Hu, Yu, Qiao, and He]{chen2025slidechat}
Ying Chen, Guoan Wang, Yuanfeng Ji, Yanjun Li, Jin Ye, Tianbin Li, Ming Hu, Rongshan Yu, Yu Qiao, and Junjun He.
\newblock {SlideChat}: A large vision-language assistant for whole-slide pathology image understanding.
\newblock In \emph{Proceedings of the IEEE/CVF Conference on Computer Vision and Pattern Recognition (CVPR)}, pages 5134--5143, 2025{\natexlab{b}}.

\bibitem[Chen et~al.(2026{\natexlab{b}})Chen, Hou, Lin, Wang, Bie, Wang, Zhou, Li, Tan, Liang, Chan, and Chen]{chen2026pathsegmentor}
Zhixuan Chen, Junlin Hou, Liqi Lin, Yihui Wang, Yequan Bie, Xi Wang, Yanning Zhou, Danyi Li, Hongxuan Tan, Li Liang, Ronald Cheong~Kin Chan, and Hao Chen.
\newblock Segment anything in pathology images with natural language.
\newblock \emph{Nature Computational Science}, 6:\penalty0 1024--1038, 2026{\natexlab{b}}.

\bibitem[Dettmers et~al.(2023)Dettmers, Pagnoni, Holtzman, and Zettlemoyer]{dettmers2023qlora}
Tim Dettmers, Artidoro Pagnoni, Ari Holtzman, and Luke Zettlemoyer.
\newblock {QLoRA}: Efficient finetuning of quantized {LLMs}.
\newblock In \emph{Advances in Neural Information Processing Systems}, 2023.

\bibitem[Dinkelbach(1967)]{dinkelbach1967nonlinear}
Werner Dinkelbach.
\newblock On nonlinear fractional programming.
\newblock \emph{Management Science}, 13\penalty0 (7):\penalty0 492--498, 1967.

\bibitem[Ehteshami~Bejnordi et~al.(2017)Ehteshami~Bejnordi, Veta, van Diest, et~al.]{bejnordi2017diagnostic}
Babak Ehteshami~Bejnordi, Mitko Veta, Paul~J van Diest, et~al.
\newblock Diagnostic assessment of deep learning algorithms for detection of lymph node metastases in women with breast cancer.
\newblock \emph{JAMA}, 318\penalty0 (22):\penalty0 2199--2210, 2017.

\bibitem[Filiot et~al.(2024)Filiot, Jacob, Mac~Kain, and Saillard]{filiot2024phikonv2}
Alexandre Filiot, Paul Jacob, Alice Mac~Kain, and Charlie Saillard.
\newblock {Phikon-v2}, a large and public feature extractor for biomarker prediction.
\newblock \emph{arXiv preprint arXiv:2409.09173}, 2024.

\bibitem[Friedman(2001)]{friedman2001greedy}
Jerome~H. Friedman.
\newblock Greedy function approximation: A gradient boosting machine.
\newblock \emph{Annals of Statistics}, 29\penalty0 (5):\penalty0 1189--1232, 2001.

\bibitem[Ge et~al.(2026{\natexlab{a}})Ge, Zhan, Zhao, Zhang, Wang, Liu, Yang, Li, Zhang, Dong, Zhang, Liu, Crispin-Ortuzar, Fu, Li, and Gao]{ge2026pathctm}
Jiusong Ge, Yingkang Zhan, Wenjie Zhao, Di Zhang, Ke Wang, Jiashuai Liu, Chunze Yang, Chengzu Li, Jian Zhang, Yuxin Dong, Ni Zhang, Qidong Liu, Mireia Crispin-Ortuzar, Huazhu Fu, Chen Li, and Zeyu Gao.
\newblock Thinking in scales: Accelerating gigapixel pathology image analysis via adaptive continuous reasoning.
\newblock In \emph{Proceedings of the 43rd International Conference on Machine Learning}, pages 34407--34417, 2026{\natexlab{a}}.

\bibitem[Ge et~al.(2026{\natexlab{b}})Ge, Zhang, Zhan, Liu, Gong, Wu, Crispin, Li, and Gao]{ge2026progis}
Jiusong Ge, Di Zhang, Yingkang Zhan, Jiashuai Liu, Tieliang Gong, Jialun Wu, Mireia Crispin, Chen Li, and Zeyu Gao.
\newblock {ProGIS}: Prototype-guided interactive segmentation for pathological images.
\newblock \emph{IEEE Transactions on Medical Imaging}, 45\penalty0 (3):\penalty0 881--892, 2026{\natexlab{b}}.

\bibitem[Ghezloo et~al.(2025)Ghezloo, Seyfioglu, Soraki, Ikezogwo, Li, Vivekanandan, Elmore, Krishna, and Shapiro]{ghezloo2025pathfinder}
Fatemeh Ghezloo, Mehmet~Saygin Seyfioglu, Rustin Soraki, Wisdom~O. Ikezogwo, Beibin Li, Tejoram Vivekanandan, Joann~G. Elmore, Ranjay Krishna, and Linda Shapiro.
\newblock {PathFinder}: A multi-modal multi-agent system for medical diagnostic decision-making applied to histopathology.
\newblock In \emph{Proceedings of the IEEE/CVF International Conference on Computer Vision (ICCV)}, pages 23431--23441, 2025.

\bibitem[Griebel et~al.(2026)Griebel, Archit, and Pape]{griebel2026pathosam}
Titus Griebel, Anwai Archit, and Constantin Pape.
\newblock Segment anything for histopathology.
\newblock In \emph{Proceedings of The 8th International Conference on Medical Imaging with Deep Learning}, pages 515--546. PMLR, 2026.
\newblock Conference held in 2025.

\bibitem[Gupta and Kembhavi(2023)]{gupta2023visprog}
Tanmay Gupta and Aniruddha Kembhavi.
\newblock Visual programming: Compositional visual reasoning without training.
\newblock In \emph{Proceedings of the IEEE/CVF Conference on Computer Vision and Pattern Recognition}, pages 14953--14962, 2023.

\bibitem[He et~al.(2016)He, Zhang, Ren, and Sun]{he2016resnet}
Kaiming He, Xiangyu Zhang, Shaoqing Ren, and Jian Sun.
\newblock Deep residual learning for image recognition.
\newblock In \emph{Proceedings of the IEEE Conference on Computer Vision and Pattern Recognition}, pages 770--778, 2016.

\bibitem[He et~al.(2020)He, Zhang, Mou, Xing, and Xie]{he2020pathvqa}
Xuehai He, Yichen Zhang, Luntian Mou, Eric Xing, and Pengtao Xie.
\newblock {PathVQA}: 30000+ questions for medical visual question answering.
\newblock \emph{arXiv preprint arXiv:2003.10286}, 2020.

\bibitem[He et~al.(2026)He, Zhang, Gao, Li, Hong, Chen, Jiang, Fu, and Zhang]{he2026rsagent}
Xingqi He, Yujie Zhang, Shuyong Gao, Wenjie Li, Lingyi Hong, Mingxi Chen, Kaixun Jiang, Jiyuan Fu, and Wenqiang Zhang.
\newblock {RSAgent}: Learning to reason and act via multi-turn tool invocations for text-guided segmentation.
\newblock In \emph{Proceedings of the 43rd International Conference on Machine Learning}, pages 42242--42266, 2026.

\bibitem[Howard(1966)]{howard1966information}
Ronald~A. Howard.
\newblock Information value theory.
\newblock \emph{IEEE Transactions on Systems Science and Cybernetics}, 2\penalty0 (1):\penalty0 22--26, 1966.

\bibitem[Hu et~al.(2022)Hu, Shen, Wallis, Allen-Zhu, Li, Wang, Wang, and Chen]{hu2022lora}
Edward~J. Hu, Yelong Shen, Phillip Wallis, Zeyuan Allen-Zhu, Yuanzhi Li, Shean Wang, Lu Wang, and Weizhu Chen.
\newblock {LoRA}: Low-rank adaptation of large language models.
\newblock In \emph{International Conference on Learning Representations}, 2022.

\bibitem[Huang et~al.(2026)Huang, Lyu, Lou, Hu, Hu, Abousamra, Han, Guo, Zhou, Chen, and Wang]{huang2026histoselect}
Wentao Huang, Weimin Lyu, Peiliang Lou, Qingqiao Hu, Xiaoling Hu, Shahira Abousamra, Wenchao Han, Ruifeng Guo, Jiawei Zhou, Chao Chen, and Chen Wang.
\newblock Act like a pathologist: Tissue-aware whole slide image reasoning.
\newblock In \emph{Proceedings of the IEEE/CVF Conference on Computer Vision and Pattern Recognition}, pages 6972--6981, 2026.

\bibitem[Ikezogwo et~al.(2023)Ikezogwo, Seyfioglu, Ghezloo, Geva, Mohammed, Anand, Krishna, and Shapiro]{ikezogwo2023quilt}
Wisdom~O. Ikezogwo, Mehmet~Saygin Seyfioglu, Fatemeh Ghezloo, Dylan Geva, Fatwir~S. Mohammed, Pavan~K. Anand, Ranjay Krishna, and Linda Shapiro.
\newblock {Quilt-1M}: One million image-text pairs for histopathology.
\newblock In \emph{Advances in Neural Information Processing Systems, Datasets and Benchmarks Track}, 2023.

\bibitem[Isensee et~al.(2021)Isensee, Jaeger, Kohl, Petersen, and Maier-Hein]{isensee2021nnunet}
Fabian Isensee, Paul~F. Jaeger, Simon A.~A. Kohl, Jens Petersen, and Klaus~H. Maier-Hein.
\newblock {nnU-Net}: a self-configuring method for deep learning-based biomedical image segmentation.
\newblock \emph{Nature Methods}, 18:\penalty0 203--211, 2021.

\bibitem[Jiang et~al.(2026)Jiang, Li, Xu, et~al.]{jiang2026ibisagent}
Y Jiang, Q Li, B Xu, et~al.
\newblock {IBISAgent}: Reinforcing pixel-level visual reasoning in {MLLMs} for universal biomedical object referring and segmentation.
\newblock In \emph{Proceedings of the IEEE/CVF Conference on Computer Vision and Pattern Recognition}, pages 20996--21005, 2026.

\bibitem[Kim et~al.(2021)Kim, Jang, Lee, et~al.]{kim2021paip}
Yoo~Jung Kim, Hyungjoon Jang, Kyoungbun Lee, et~al.
\newblock {PAIP} 2019: Liver cancer segmentation challenge.
\newblock \emph{Medical Image Analysis}, 67:\penalty0 101854, 2021.

\bibitem[Lai et~al.(2024)Lai, Tian, Chen, Li, Yuan, Liu, and Jia]{lai2024lisa}
Xin Lai, Zhuotao Tian, Yukang Chen, Yanwei Li, Yuhui Yuan, Shu Liu, and Jiaya Jia.
\newblock {LISA}: Reasoning segmentation via large language model.
\newblock In \emph{Proceedings of the IEEE/CVF Conference on Computer Vision and Pattern Recognition}, pages 9579--9589, 2024.

\bibitem[{LASA Team} et~al.(2025){LASA Team}, Xu, Chan, Li, et~al.]{xu2025lingshu}
{LASA Team}, Weiwen Xu, Hou~Pong Chan, Long Li, et~al.
\newblock Lingshu: A generalist foundation model for unified multimodal medical understanding and reasoning.
\newblock \emph{arXiv preprint arXiv:2506.07044}, 2025.

\bibitem[Lipton et~al.(2014)Lipton, Elkan, and Naryanaswamy]{lipton2014thresholding}
Zachary~C. Lipton, Charles Elkan, and Balakrishnan Naryanaswamy.
\newblock Optimal thresholding of classifiers to maximize {F1} measure.
\newblock In \emph{Machine Learning and Knowledge Discovery in Databases (ECML PKDD)}, pages 225--239, 2014.

\bibitem[Liu et~al.(2024)Liu, Yang, van Diest, Pluim, and Veta]{liu2024wsisam}
Hong Liu, Haosen Yang, Paul~J. van Diest, Josien P.~W. Pluim, and Mitko Veta.
\newblock {WSI-SAM}: Multi-resolution segment anything model ({SAM}) for histopathology whole-slide images.
\newblock In \emph{Proceedings of the MICCAI Workshop on Computational Pathology}, pages 25--37. PMLR, 2024.

\bibitem[Liu et~al.(2017)Liu, Gadepalli, Norouzi, Dahl, Kohlberger, Boyko, Venugopalan, Timofeev, Nelson, Corrado, Hipp, Peng, and Stumpe]{liu2017detecting}
Yun Liu, Krishna Gadepalli, Mohammad Norouzi, George~E. Dahl, Timo Kohlberger, Aleksey Boyko, Subhashini Venugopalan, Aleksei Timofeev, Philip~Q. Nelson, Greg~S. Corrado, Jason~D. Hipp, Lily Peng, and Martin~C. Stumpe.
\newblock Detecting cancer metastases on gigapixel pathology images.
\newblock \emph{arXiv preprint arXiv:1703.02442}, 2017.

\bibitem[Long et~al.(2015)Long, Shelhamer, and Darrell]{long2015fcn}
Jonathan Long, Evan Shelhamer, and Trevor Darrell.
\newblock Fully convolutional networks for semantic segmentation.
\newblock In \emph{Proceedings of the IEEE Conference on Computer Vision and Pattern Recognition}, pages 3431--3440, 2015.

\bibitem[Lu et~al.(2024{\natexlab{a}})Lu, Chen, Williamson, Chen, Liang, Ding, Jaume, Odintsov, Le, Gerber, Parwani, Zhang, and Mahmood]{lu2024conch}
Ming~Y. Lu, Bowen Chen, Drew F.~K. Williamson, Richard~J. Chen, Ivy Liang, Tong Ding, Guillaume Jaume, Igor Odintsov, Long~Phi Le, Georg Gerber, Anil~V. Parwani, Andrew Zhang, and Faisal Mahmood.
\newblock A visual-language foundation model for computational pathology.
\newblock \emph{Nature Medicine}, 30:\penalty0 863--874, 2024{\natexlab{a}}.

\bibitem[Lu et~al.(2024{\natexlab{b}})Lu, Chen, Williamson, Chen, Zhao, et~al.]{lu2024pathchat}
Ming~Y. Lu, Bowen Chen, Drew F.~K. Williamson, Richard~J. Chen, Melissa Zhao, et~al.
\newblock A multimodal generative {AI} copilot for human pathology.
\newblock \emph{Nature}, 634:\penalty0 466--473, 2024{\natexlab{b}}.

\bibitem[Lyu et~al.(2025)Lyu, Liang, Chen, Ding, Yang, Huang, Zhang, He, and Shen]{lyu2025wsiagents}
Xinheng Lyu, Yuci Liang, Wenting Chen, Meidan Ding, Jiaqi Yang, Guolin Huang, Daokun Zhang, Xiangjian He, and Linlin Shen.
\newblock {WSI-Agents}: A collaborative multi-agent system for multi-modal whole slide image analysis.
\newblock In \emph{Medical Image Computing and Computer Assisted Intervention -- MICCAI 2025}, pages 680--690. Springer Nature Switzerland, 2025.

\bibitem[Ma et~al.(2024)Ma, He, Li, Han, You, and Wang]{ma2024medsam}
Jun Ma, Yuting He, Feifei Li, Lin Han, Chenyu You, and Bo Wang.
\newblock Segment anything in medical images.
\newblock \emph{Nature Communications}, 15:\penalty0 654, 2024.

\bibitem[Milletari et~al.(2016)Milletari, Navab, and Ahmadi]{milletari2016vnet}
Fausto Milletari, Nassir Navab, and Seyed-Ahmad Ahmadi.
\newblock {V-Net}: Fully convolutional neural networks for volumetric medical image segmentation.
\newblock In \emph{International Conference on 3D Vision}, pages 565--571, 2016.

\bibitem[Mnih et~al.(2014)Mnih, Heess, Graves, and Kavukcuoglu]{mnih2014ram}
Volodymyr Mnih, Nicolas Heess, Alex Graves, and Koray Kavukcuoglu.
\newblock Recurrent models of visual attention.
\newblock In \emph{Advances in Neural Information Processing Systems}, 2014.

\bibitem[Mohamad et~al.(2026)Mohamad, Ponzio, Gassier, et~al.]{mohamad2026interactivewsi}
M Mohamad, F Ponzio, M Gassier, et~al.
\newblock Interactive whole slide images for {RL}-based tumour segmentation, 2026.

\bibitem[Neto et~al.(2024)Neto, Montezuma, Oliveira, et~al.]{neto2024impcrs}
Pedro~C. Neto, Diana Montezuma, Sara~P. Oliveira, et~al.
\newblock An interpretable machine learning system for colorectal cancer diagnosis from pathology slides.
\newblock \emph{npj Precision Oncology}, 8:\penalty0 56, 2024.

\bibitem[Nowozin(2014)]{nowozin2014optimal}
Sebastian Nowozin.
\newblock Optimal decisions from probabilistic models: the intersection-over-union case.
\newblock In \emph{Proceedings of the IEEE Conference on Computer Vision and Pattern Recognition}, pages 548--555, 2014.

\bibitem[Ravi et~al.(2025)Ravi, Gabeur, Hu, et~al.]{ravi2024sam2}
Nikhila Ravi, Valentin Gabeur, Yuan-Ting Hu, et~al.
\newblock {SAM 2}: Segment anything in images and videos.
\newblock In \emph{International Conference on Learning Representations}, 2025.

\bibitem[Roucher et~al.(2025)Roucher, Villanova~del Moral, Wolf, von Werra, and Kaunism{\"a}ki]{roucher2025smolagents}
Aymeric Roucher, Albert Villanova~del Moral, Thomas Wolf, Leandro von Werra, and Erik Kaunism{\"a}ki.
\newblock smolagents: A smol library to build great agentic systems.
\newblock \url{https://github.com/huggingface/smolagents}, 2025.

\bibitem[Schick et~al.(2023)Schick, Dwivedi-Yu, Dess{\`i}, Raileanu, Lomeli, Hambro, Zettlemoyer, Cancedda, and Scialom]{schick2023toolformer}
Timo Schick, Jane Dwivedi-Yu, Roberto Dess{\`i}, Roberta Raileanu, Maria Lomeli, Eric Hambro, Luke Zettlemoyer, Nicola Cancedda, and Thomas Scialom.
\newblock Toolformer: Language models can teach themselves to use tools.
\newblock In \emph{Advances in Neural Information Processing Systems}, 2023.

\bibitem[Seyfioglu et~al.(2024)Seyfioglu, Ikezogwo, Ghezloo, Krishna, and Shapiro]{seyfioglu2024quiltllava}
Mehmet~Saygin Seyfioglu, Wisdom~O. Ikezogwo, Fatemeh Ghezloo, Ranjay Krishna, and Linda Shapiro.
\newblock {Quilt-LLaVA}: Visual instruction tuning by extracting localized narratives from open-source histopathology videos.
\newblock In \emph{Proceedings of the IEEE/CVF Conference on Computer Vision and Pattern Recognition}, pages 13183--13192, 2024.

\bibitem[Shen et~al.(2023)Shen, Song, Tan, Li, Lu, and Zhuang]{shen2023hugginggpt}
Yongliang Shen, Kaitao Song, Xu Tan, Dongsheng Li, Weiming Lu, and Yueting Zhuang.
\newblock {HuggingGPT}: Solving {AI} tasks with {ChatGPT} and its friends in hugging face.
\newblock In \emph{Advances in Neural Information Processing Systems}, 2023.

\bibitem[Sun et~al.(2025)Sun, Si, Zhu, Zhang, Shui, Ding, Lin, and Yang]{sun2025cpathagent}
Yuxuan Sun, Yixuan Si, Chenglu Zhu, Kai Zhang, Zhongyi Shui, Bowen Ding, Tao Lin, and Lin~F. Yang.
\newblock {CPathAgent}: An agent-based foundation model for interpretable high-resolution pathology image analysis mimicking pathologists' diagnostic logic.
\newblock In \emph{Advances in Neural Information Processing Systems}, 2025.

\bibitem[Sur{\'i}s et~al.(2023)Sur{\'i}s, Menon, and Vondrick]{suris2023vipergpt}
D{\'i}dac Sur{\'i}s, Sachit Menon, and Carl Vondrick.
\newblock {ViperGPT}: Visual inference via python execution for reasoning.
\newblock In \emph{Proceedings of the IEEE/CVF International Conference on Computer Vision}, pages 11888--11898, 2023.

\bibitem[Trost et~al.(2026)Trost, Zhang, Aring, Bauer, Glamann, Wessolly, Johnson, G{\"o}bel, Lerbs, Sangenne, Herrmann, Mairinger, Kopp, Michels, Rasokat, Heldwein, Wagner, Sch{\"o}mig-Markiefka, Wolf, Hartmann, Wickenhauser, Bychkov, Klussmann, Quaas, Buettner, and Tolkach]{trost2026spark}
Florian Trost, Bide Zhang, Ines Aring, Marcus Bauer, Lennert Glamann, Michael Wessolly, Kyra Johnson, Heike G{\"o}bel, Tristan Lerbs, Taban Sangenne, Peter Herrmann, Fabian Mairinger, Christopher Kopp, Sebastian Michels, Anna Rasokat, Matthias Heldwein, Steffen Wagner, Birgid Sch{\"o}mig-Markiefka, J{\"u}rgen Wolf, Sylvia Hartmann, Claudia Wickenhauser, Andrey Bychkov, Jens~Peter Klussmann, Alexander Quaas, Reinhard Buettner, and Yuri Tolkach.
\newblock An agentic framework for autonomous scientific discovery in cancer pathology.
\newblock \emph{Nature Medicine}, 32\penalty0 (6):\penalty0 2254--2266, 2026.

\bibitem[Vaidya et~al.(2026)Vaidya, Meissen, Castro, Bannur, Lazard, Williamson, Mahmood, Alvarez-Valle, Hyland, and Bouzid]{vaidya2026nova}
Anurag~J. Vaidya, Felix Meissen, Daniel~C. Castro, Shruthi Bannur, Tristan Lazard, Drew F.~K. Williamson, Faisal Mahmood, Javier Alvarez-Valle, Stephanie~L. Hyland, and Kenza Bouzid.
\newblock {NOVA}: An agentic framework for automated histopathology analysis and discovery.
\newblock In \emph{Proceedings of the Fifth Machine Learning for Health Symposium}, pages 310--349. PMLR, 2026.

\bibitem[van Rijthoven et~al.(2021)van Rijthoven, Balkenhol, Sili{\c{n}}a, van~der Laak, and Ciompi]{vanrijthoven2021hooknet}
Mart van Rijthoven, Maschenka Balkenhol, Karina Sili{\c{n}}a, Jeroen van~der Laak, and Francesco Ciompi.
\newblock {HookNet}: Multi-resolution convolutional neural networks for semantic segmentation in histopathology whole-slide images.
\newblock \emph{Medical Image Analysis}, 68:\penalty0 101890, 2021.

\bibitem[Vovk et~al.(2005)Vovk, Gammerman, and Shafer]{vovk2005algorithmic}
Vladimir Vovk, Alex Gammerman, and Glenn Shafer.
\newblock \emph{Algorithmic Learning in a Random World}.
\newblock Springer, 2005.

\bibitem[Wang et~al.(2016)Wang, Khosla, Gargeya, Irshad, and Beck]{wang2016deep}
Dayong Wang, Aditya Khosla, Rishab Gargeya, Humayun Irshad, and Andrew~H. Beck.
\newblock Deep learning for identifying metastatic breast cancer.
\newblock \emph{arXiv preprint arXiv:1606.05718}, 2016.

\bibitem[Wang et~al.(2024)Wang, Chen, Yuan, Zhang, Li, Peng, and Ji]{wang2024codeact}
Xingyao Wang, Yangyi Chen, Lifan Yuan, Yizhe Zhang, Yunzhu Li, Hao Peng, and Heng Ji.
\newblock Executable code actions elicit better {LLM} agents.
\newblock In \emph{International Conference on Machine Learning (ICML)}, 2024.

\bibitem[Wolpert(1992)]{wolpert1992stacked}
David~H. Wolpert.
\newblock Stacked generalization.
\newblock \emph{Neural Networks}, 5\penalty0 (2):\penalty0 241--259, 1992.

\bibitem[Xu et~al.(2024)Xu, Usuyama, Bagga, Zhang, Rao, Naumann, Wong, Gero, Gonz{\'a}lez, Gu, Xu, Wei, Wang, Ma, Wei, Yang, Li, Gao, Rosemon, Bower, Lee, Weerasinghe, Wright, Robicsek, Piening, Bifulco, Wang, and Poon]{xu2024gigapath}
Hanwen Xu, Naoto Usuyama, Jaspreet Bagga, Sheng Zhang, Rajesh Rao, Tristan Naumann, Cliff Wong, Zelalem Gero, Javier Gonz{\'a}lez, Yu Gu, Yanbo Xu, Mu Wei, Wenhui Wang, Shuming Ma, Furu Wei, Jianwei Yang, Chunyuan Li, Jianfeng Gao, Jaylen Rosemon, Tucker Bower, Soohee Lee, Roshanthi Weerasinghe, Bill~J. Wright, Ari Robicsek, Brian Piening, Carlo Bifulco, Sheng Wang, and Hoifung Poon.
\newblock A whole-slide foundation model for digital pathology from real-world data.
\newblock \emph{Nature}, 630:\penalty0 181--188, 2024.

\bibitem[Yang et~al.(2025)Yang, Park, Yim, and Kim]{yang2025mftrans}
Sungkyu Yang, Woohyun Park, Kwangil Yim, and Mansu Kim.
\newblock {MFTrans}: A multi-resolution fusion transformer for robust tumor segmentation in whole slide images.
\newblock In \emph{Proceedings of the Winter Conference on Applications of Computer Vision}, pages 4595--4605, 2025.

\bibitem[Yao et~al.(2023)Yao, Zhao, Yu, Du, Shafran, Narasimhan, and Cao]{yao2023react}
Shunyu Yao, Jeffrey Zhao, Dian Yu, Nan Du, Izhak Shafran, Karthik Narasimhan, and Yuan Cao.
\newblock {ReAct}: Synergizing reasoning and acting in language models.
\newblock In \emph{International Conference on Learning Representations}, 2023.

\bibitem[Zadrozny and Elkan(2002)]{zadrozny2002transforming}
Bianca Zadrozny and Charles Elkan.
\newblock Transforming classifier scores into accurate multiclass probability estimates.
\newblock In \emph{ACM SIGKDD International Conference on Knowledge Discovery and Data Mining}, pages 694--699, 2002.

\bibitem[Zhang et~al.(2026)Zhang, Zhang, Guo, et~al.]{zhang2026pathor1}
W Zhang, P Zhang, J Guo, et~al.
\newblock {Patho-R1}: A multimodal reinforcement learning-based pathology expert reasoner.
\newblock In \emph{Proceedings of the AAAI Conference on Artificial Intelligence}, pages 28418--28426, 2026.

\bibitem[Zhu et~al.(2025)Zhu, Tian, Chen, et~al.]{zhu2025segagent}
M Zhu, Y Tian, H Chen, et~al.
\newblock {SegAgent}: Exploring pixel understanding capabilities in {MLLMs} by imitating human annotator trajectories.
\newblock In \emph{Proceedings of the IEEE/CVF Conference on Computer Vision and Pattern Recognition}, pages 3686--3696, 2025.

\end{thebibliography}
}
\end{document}